\documentclass[11pt]{article}
\usepackage{latexml}
\usepackage{latex/report_style}
\usepackage{graphicx}
\usepackage{booktabs,multirow,colortbl}
\usepackage[table]{xcolor}
\definecolor{gain}{HTML}{3E7837}
\definecolor{loss}{HTML}{C21B1F}
\definecolor{oursrow}{HTML}{EEF3FA}
\definecolor{ours}{HTML}{226FD5}
\newcommand{\up}[1]{\,{\scriptsize\textcolor{gain}{$\uparrow$#1}}}
\newcommand{\down}[1]{\,{\scriptsize\textcolor{loss}{$\downarrow$#1}}}
\newcommand{\grouprow}[2]{\rowcolor{gray!12}\multicolumn{#1}{l}{\textbf{#2}}\\}

\newcommand{\cone}{\ding{172}}
\newcommand{\ctwo}{\ding{173}}
\newcommand{\cthree}{\ding{174}}
\definecolor{setfit}{HTML}{7393B6}
\definecolor{setunseen}{HTML}{43618A}
\definecolor{setood}{HTML}{1C3152}
\usepackage{array}\usepackage{tikz}\usetikzlibrary{shapes.misc}
\iflatexml
\newcommand{\settingchip}[2]{\textcolor{#1}{\textbf{#2}}}
\else
\newcommand{\settingchip}[2]{\tikz[baseline=(c.base)]\node[rounded rectangle,fill=#1,text=white,inner xsep=0.55em,inner ysep=0.2em,font=\footnotesize\bfseries](c){#2};}
\fi
\newcommand{\gain}[1]{\,{\footnotesize\bfseries\textcolor{gain}{$\uparrow$#1}}}
\runningtitle{FlashRobo: Your VLM is a Robot Policy via Real-Time Reasoning}
\contactline{Contact: xiyuany4@illinois.edu, lingjie7@illinois.edu, liaozhenyu2004@gmail.com}
\firstpagelogos{\rlap{\raisebox{31pt}[0pt][0pt]{\includegraphics[height=20pt]{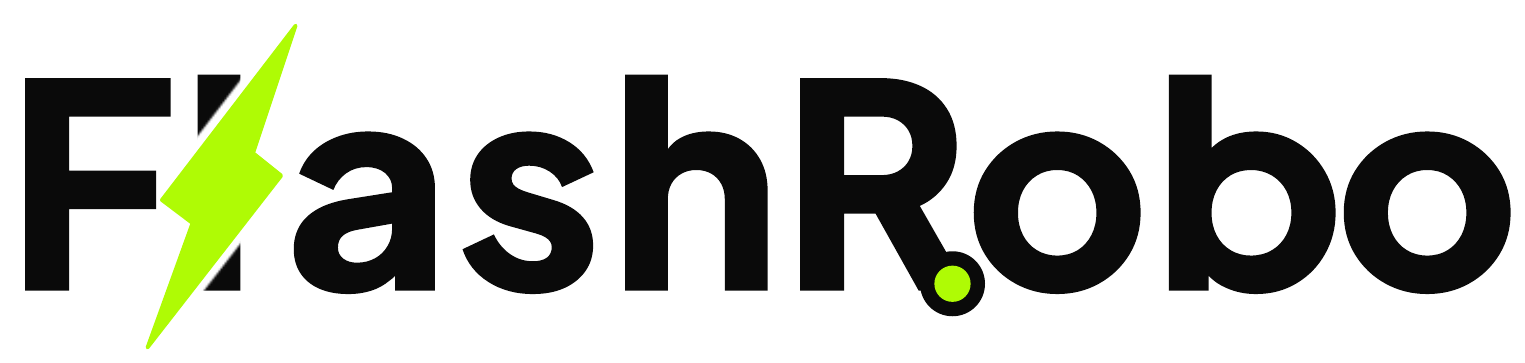}}}\makebox[\textwidth][s]{\rowlogo[12pt]{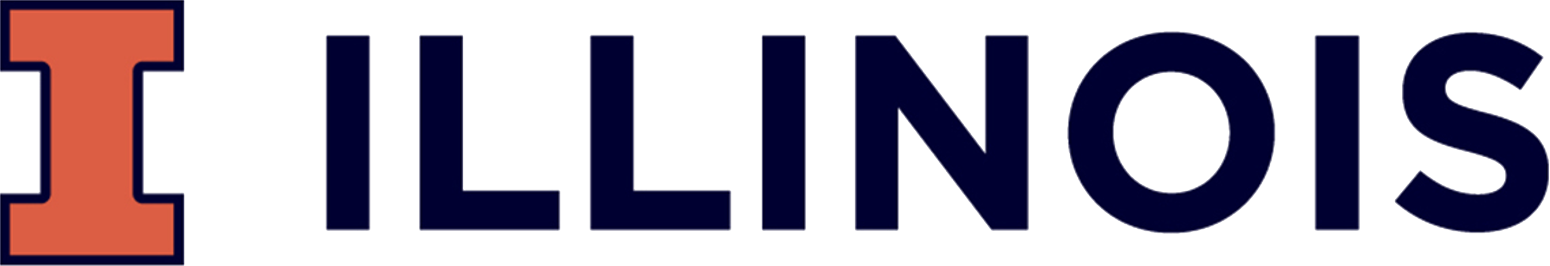}\hfill\rowlogo[13.8pt]{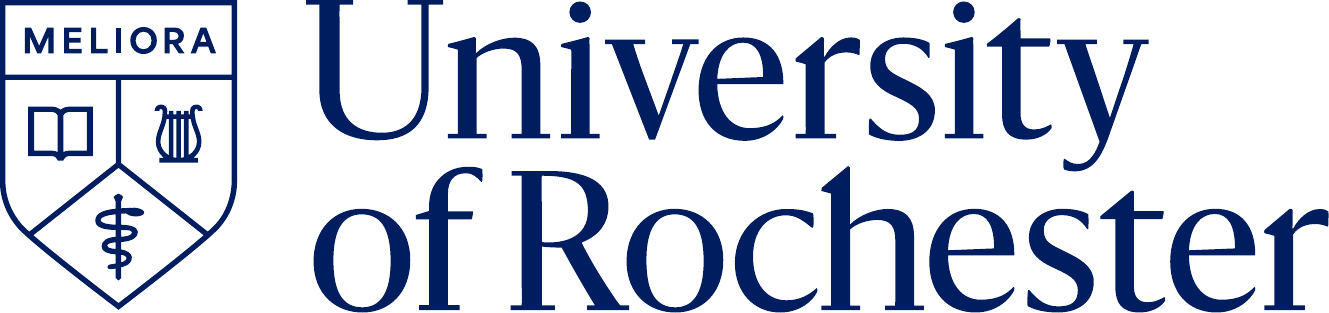}\hfill\rowlogo[15.6pt]{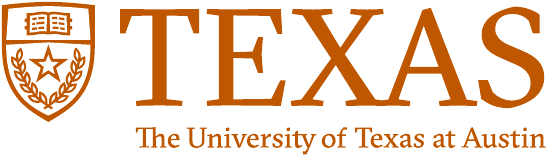}\hfill\rowlogo[12pt]{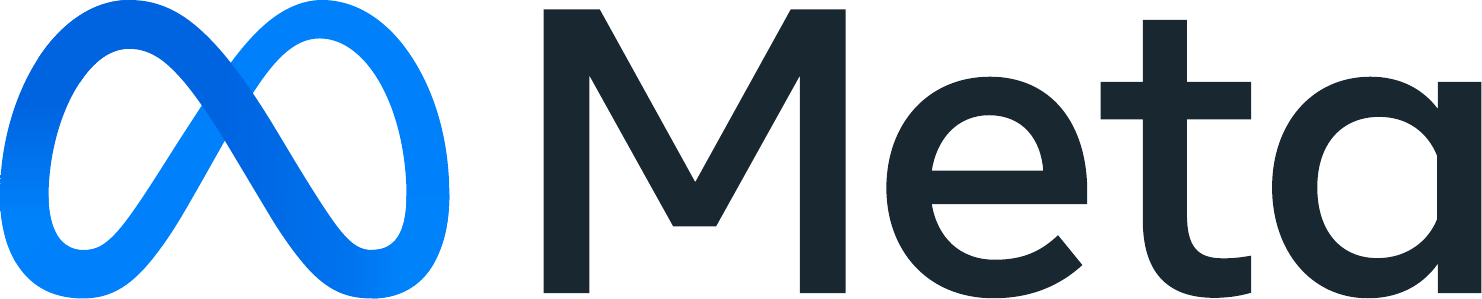}\hfill\rowlogo[15.4pt]{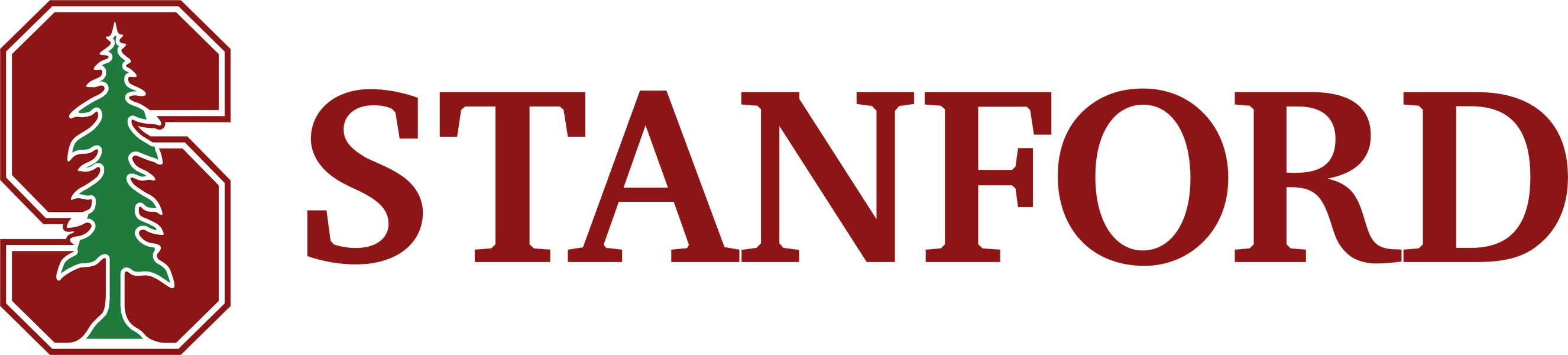}\hfill\rowlogo[13.8pt]{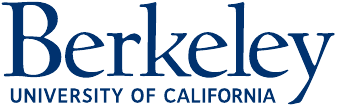}\hfill\rowlogo[9.2pt]{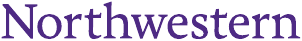}}}
\firstpagelogosright{}
\hypersetup{pdftitle={FlashRobo: Your VLM is a Robot Policy via Real-Time Reasoning},pdfauthor={Xiyuan Yang, Lingjie Chen, Pinxin Liu, Shentao Yang, Tianxin Wei, Chenyue Li, Xuying Ning, Yuejia Li, Jing Lyu, Jianshu Zhang, Bingxuan Li, Rui Pan, Hanghang Tong, Jingrui He, Zhenyu Liao}}
\begin{document}
\begin{titleband}{FlashRobo: Your VLM is a Robot Policy via Real-Time Reasoning}{%
\textbf{Xiyuan Yang}$^{1\dagger}$, \textbf{Lingjie Chen}$^{1\dagger}$, \textbf{Pinxin Liu}$^{2\dagger}$, \textbf{Shentao Yang}$^{3}$, \textbf{Tianxin Wei}$^{4}$,\par\vspace{2pt}
\textbf{Chenyue Li}$^{5}$, \textbf{Xuying Ning}$^{1}$, \textbf{Yuejia Li}$^{6}$, \textbf{Jing Lyu}$^{7}$, \textbf{Jianshu Zhang}$^{8}$,\par\vspace{2pt}
\textbf{Bingxuan Li}$^{1}$, \textbf{Rui Pan}$^{1}$, \textbf{Hanghang Tong}$^{1*}$, \textbf{Jingrui He}$^{1*}$, \textbf{Zhenyu Liao}$^{7*}$\par\vspace{7pt}
{\affilfont \mbox{$^{1}$University of Illinois Urbana-Champaign} \quad \mbox{$^{2}$University of Rochester} \quad \mbox{$^{3}$The University of Texas at Austin}\par\vspace{1pt}
\mbox{$^{4}$Meta} \quad \mbox{$^{5}$Stanford University} \quad \mbox{$^{6}$University of California, Berkeley}\par\vspace{1pt}
\mbox{$^{7}$Independent researcher} \quad \mbox{$^{8}$Northwestern University}\par\vspace{1pt}
\mbox{$^{\dagger}$Equal contribution} \quad \mbox{$^{*}$Corresponding authors}\par}}
\abstracthead
Open vision-language models (VLMs) show strong performance and generalization as robot policies on embodied benchmarks such as LIBERO, LIBERO-Pro, RoboDojo, and RoboLab-120.
However, they often think too much: more than 3,200 reasoning tokens per decision on average, which leads to over 4 s of latency per action even when served on a GB300.
In this report, we present FlashRobo, a general framework that lets an open VLM policy reason and act in near real time.
FlashRobo has three components: a post-training recipe for efficient reasoning, a recipe for training a dedicated draft model for multi-token prediction, and a decode megakernel extended to two GPUs.
Post-training cuts the generated tokens per episode to 0.66$\times$ those of the base policy while raising the success rate by 4.4 points, both on average over four benchmarks and two budgets, the draft model raises the acceptance length from 3.2 to 4.06, and the megakernel runs a decoding step in 4.6 ms against 8.2 ms for SGLang.
Together, they bring the thinking time per LIBERO decision from 18.2 s to 1.3 s: the VLM policy runs at about 1 Hz, and half of its decisions on LIBERO take under 0.75 s with full chains of thought.
We release the whole pipeline, so that it can be applied to any open VLM.
\par\vspace{9pt}\noindent
\linkrow{figures/brand/icon_web}{Project Page:}{https://xiyuanyang45.github.io/FlashRobo/}\par\vspace{1.5pt}\noindent
\linkrow{figures/brand/icon_github}{Code:}{https://github.com/xiyuanyang45/FlashRobo}\par\vspace{1.5pt}\noindent
\linkrowto{figures/brand/icon_hf}{Models:}{https://huggingface.co/collections/DCTR/flashrobo-6b1224b4b49760f678db3fc1}{https://huggingface.co/collections/DCTR/flashrobo}
\end{titleband}

\section{Introduction}
\label{sec:intro}
Reasoning models are used as general agents for coding, mathematics, and computer use, and they do each of these tasks through text.
Robot manipulation can be posed in the same way: the model reads the camera frames and the arm state, reasons in text, and writes the next end-effector pose, with no action head and no separate policy network.
We take this VLM-native route and treat manipulation as one more task of a general agent, in parallel with the three above.
Policies of this kind already reach strong success rates on LIBERO, LIBERO-Pro, RoboDojo, and RoboLab-120 \citep{pear,neso,roma,motormind,libero,liberopro,robodojo,robolab}.

Vision-language-action models (VLAs) and world action models (WAMs) address the same tasks with models that are built and trained for action \citep{pi05,dreamzero}.
They lead on the tasks they are trained on, where $\pi_{0.5}$ reaches 96.9\% on LIBERO, but the order reverses on perturbed tasks and on an unseen arm (Section~\ref{sec:general}).
The VLM-native route makes the opposite trade.
It starts from the most general model, which transfers to tasks and arms it was not trained on, and it pays for this generality with long reasoning before every action.

This reasoning is what keeps a VLM policy from real time.
PEAR-27B, the policy we start from, writes 3.23k reasoning tokens per decision at its default effort \citep{pear}.
Its published deployment on a GB300 decodes 747 tokens per second with a draft model and a megakernel, so one decision still takes about 4.3 s.
A robot that waits this long between moves is far from real-time control.

The thinking time of one decision is the product of three factors,
\begin{equation}
t_{\text{think}} \;=\; N_{\text{tok}} \times \frac{t_{\text{step}}}{a},
\label{eq:time}
\end{equation}
where $N_{\text{tok}}$ is the number of tokens the policy writes for the decision, $t_{\text{step}}$ is the time of one decoding step, and $a$ is the acceptance length, i.e., the number of tokens that one step yields under multi-token prediction.
This factorization raises two questions:
(i) how many of the tokens can be removed without losing success, and (ii) how fast can the remaining tokens be decoded for a single request?

FlashRobo answers question (i) with \cone{} efficient-reasoning post-training.
Since a reward for success alone never penalizes a long chain of thought, we post-train the policy by reinforcement learning with a reward that prefers the shorter of two successes, and only on scenes that the policy already solves.
This post-training lowers $N_{\text{tok}}$.

FlashRobo answers question (ii) with two components that act on the other two factors.
\ctwo{} Multi-token prediction with a draft model trained on the policy's own rollouts raises $a$.
\cthree{} Deployment optimization lowers $t_{\text{step}}$: NVFP4 weights, and PEAR's open-source decode megakernel, which we extend to tensor parallelism across two GPUs.

\begin{figure}[t]
\centering
\includegraphics[width=\linewidth]{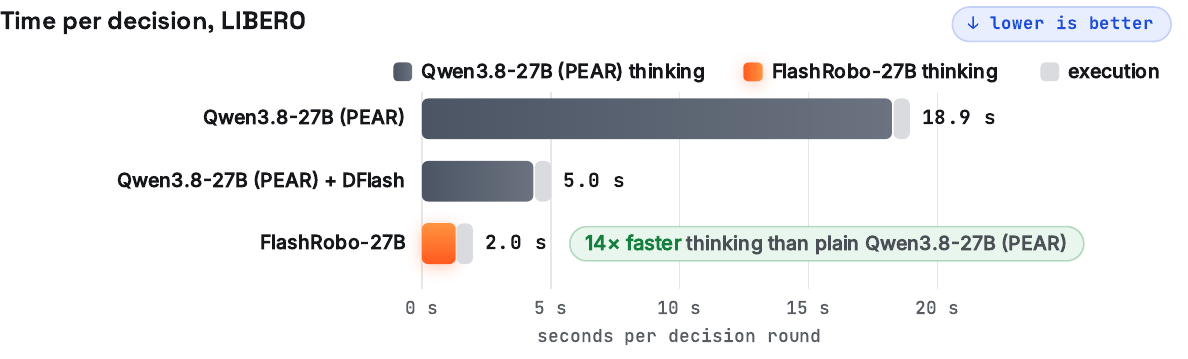}
\caption{\textbf{FlashRobo cuts the thinking time of a LIBERO decision by 14$\times$.} Seconds per decision: thinking plus 0.69 s of execution. The first bar is PEAR-27B, the final release of Qwen3.8-27B (PEAR), with plain autoregressive decoding (177 tokens per second), the second its published deployment with a draft model and a megakernel on a GB300 (747 tokens per second), the third FlashRobo-27B.}
\label{fig:time}
\end{figure}

Figure~\ref{fig:time} shows the result on LIBERO.
Against PEAR-27B without acceleration, the thinking time per decision falls from 18.2 s to 1.3 s, a factor of 14.
Against PEAR-27B as published, with its draft model and megakernel, it falls from 4.3 s to 1.3 s, a factor of 3.4.
The median decision takes 0.73 s on LIBERO, and the VLM policy runs at about 1 Hz: 1.37 Hz on LIBERO and 0.78 Hz on RoboDojo.
At the same time, the success rate rises by 4.4 points on average over eight benchmark and budget pairs (Section~\ref{sec:post}): at a 128k budget FlashRobo-27B reaches 74.3\% on LIBERO, 63.6\% on LIBERO-Pro, and 33.3\% on RoboLab-120 without any training on that benchmark (Table~\ref{tab:success}).

Our contributions are summarized as follows:
\begin{itemize}
\item We introduce a length-aware, success-gated reward for RL post-training of a VLM policy, which cuts the generated tokens per episode to 0.66$\times$ those of PEAR-27B and raises the success rate by 4.4 percentage points, both on average over eight benchmark and budget pairs (Section~\ref{sec:post}).
\item We train a draft model on the policy's own rollouts, which raises the acceptance length from 3.2 to 4.06 and decodes 3.5$\times$ faster than autoregressive decoding (Section~\ref{sec:draft}).
\item We extend PEAR's decode megakernel to two GPUs and serve NVFP4 weights, which runs end to end at 803 to 880 tokens per second against 423 to 534 for SGLang with the same draft model (Section~\ref{sec:deploy}).
\item We release the code of the three components and three checkpoints (Section~\ref{sec:release}).
\end{itemize}

\section{Setting}
\label{sec:setting}
This section fixes what a decision is, which benchmarks we use, and how the numbers are obtained.

\paragraph{The policy loop.}
The policy is the VLM itself, with no perception tool and no planner.
In each round, it receives the camera frames and the arm state, writes its reasoning, and ends with one JSON action that gives an end-effector pose and a gripper command.
The harness executes the action through inverse kinematics and appends the next observation to the context, which is never truncated.
We call one such round a decision, and its latency is the time to the first token plus the thinking time of Equation~\ref{eq:time}.

\paragraph{Policy frequency.}
The frequency in this report is that of the VLM policy, i.e., the number of decisions it makes per second: the inverse of the latency above, taken at the median decision.
The time to execute a move is not part of it, since the arm follows each pose in its own control loop at 20 Hz, which runs apart from the model.
On LIBERO a move takes 0.69 s on average, and Figure~\ref{fig:time} shows it as a separate part of each bar.

\paragraph{Benchmarks.}
We evaluate on four simulated manipulation benchmarks (Table~\ref{tab:bench}).
LIBERO \citep{libero} and RoboDojo \citep{robodojo} hold the tasks that both policies were trained on.
LIBERO-Pro \citep{liberopro} perturbs LIBERO with new instructions, swapped objects, and moved layouts, and neither policy was trained on it.
RoboLab-120 \citep{robolab} uses a Franka arm with a Robotiq gripper and 120 tasks that no training saw, so it is a zero-shot test.
Post-training used 1,024 of the 2,000 LIBERO episodes and 256 of the 328 RoboDojo layouts.

\begin{table}[!ht]
\caption{\textbf{The four simulated benchmarks and what each one tests.} The color of a test setting marks its benchmarks in the figures and tables that follow.}
\label{tab:bench}
\centering\small\renewcommand{\arraystretch}{1.28}
\begin{tabular}{l>{\raggedright\arraybackslash}p{3.9cm}>{\raggedright\arraybackslash}p{5.2cm}ll}
\toprule
Benchmark & Test setting & Tasks & Robot & Simulator \\
\midrule
LIBERO & \settingchip{setfit}{Training tasks} & 40 tasks in 4 suites & Franka & MuJoCo \\
RoboDojo & \settingchip{setfit}{Training tasks} & 2 tasks (pick-up, block alignment) in 328 layouts & two ARX X5 arms & Isaac Sim \\
LIBERO-Pro & \settingchip{setunseen}{Unseen tasks} & the 40 LIBERO tasks under 4 perturbations: new instructions, swapped objects, moved layouts & Franka & MuJoCo \\
RoboLab-120 & \settingchip{setood}{Unseen arm and tasks} & 120 tasks, zero-shot & Franka + Robotiq & Isaac Sim \\
\bottomrule
\end{tabular}
\end{table}

\paragraph{Policies.}
The base policy is PEAR-27B, the final release of Qwen3.8-27B-PEAR \citep{pear,qwen38}, which we evaluate ourselves.
FlashRobo-27B is this policy after our post-training.
Both run in the PEAR evaluation harness with its default sampling (temperature 1.0, top-$p$ 0.95, thinking at the default effort) and BF16 weights.

\paragraph{Prompts and picture cards.}
Each policy uses the prompt it was trained with.
PEAR-27B uses PEAR's own prompt, and FlashRobo-27B uses the same prompt plus picture cards on LIBERO, LIBERO-Pro, and RoboDojo.
A picture card is a small image of one scene object with its name, and the first user turn lists one card per object (Appendix~\ref{app:cards}).
RoboLab-120 has no cards, so both policies see the same prompt there.

\paragraph{Generation budget.}
The generation budget is the maximum number of tokens that an episode may spend after its first prompt, counting the policy's turns and the observations appended after each action.
An episode that reaches the budget ends as a failure.
We evaluate every benchmark at three budgets: 64k, 128k, and 256k, the value of the PEAR paper.

\paragraph{Metrics.}
The success rate is the number of successful episodes divided by the number of episodes attempted, including those that the budget or the simulator ended.
The generated tokens per episode are the tokens that the policy writes, averaged over all episodes with failures included and without the observation tokens.
The 95\% interval of a success rate is about $\pm$2.0 points on LIBERO, $\pm$2.4 on LIBERO-Pro, and $\pm$8 on RoboLab-120.
Speed is reported in tokens per second (TPS) for one request at a time, since a robot waits for every decision.

\section{FlashRobo}
\label{sec:method}
This section describes the three components in the order of Equation~\ref{eq:time}, each with its own measurement.

\subsection{Efficient reasoning: 0.66$\times$ tokens, +4.4 points of success}
\label{sec:post}

\paragraph{Reward.}
PEAR trains its policy with a binary reward, so a success after 3,000 tokens of reasoning earns as much as a success after 30,000.
To make length count, we post-train with a reward that compares the successes of one scene with each other.
Each training step samples 12 scenes and rolls each one out 8 times.
A failed rollout earns 0, and a successful rollout $i$ earns
\begin{equation}
r_i \;=\; 1 - \lambda(p)\,\Bigl(1 - \max\Bigl(f,\ \frac{L_{\min}}{L_i}\Bigr)\Bigr),
\label{eq:reward}
\end{equation}
where $L_i$ is the length of the rollout, i.e., its generated tokens plus a fixed cost $c$ per decision, $L_{\min}$ is the length of the shortest success among the 8, $f$ is a floor, and $p$ is the fraction of the 8 that succeed.

\paragraph{Reading the reward.}
The shortest success of a scene always earns 1, and a longer success earns less in proportion to its length, but never less than $f$.
The gate $\lambda(p)$ is 0 while at most half of the rollouts succeed and rises linearly to 1 when all 8 succeed.
Length therefore costs nothing on a scene that the policy rarely solves, where a rare and long success keeps its full reward.
The cost $c$ charges every additional decision, so the policy cannot shorten its reasoning by splitting it over more rounds.

\paragraph{Training.}
We optimize Equation~\ref{eq:reward} with GRPO \citep{grpo}, where the advantage of a rollout is its reward minus the mean reward of its group, without a division by the standard deviation \citep{drgrpo}.
The update is a LoRA \citep{lora} of rank 64 on the attention and Gated DeltaNet \citep{gateddelta} projections, trained for 76 steps at a learning rate of $2\times10^{-5}$.
We set $c$ to 900 tokens on LIBERO and 2,500 on RoboDojo, and $f$ to 0.60 and 0.75.
Training runs on one machine with 8 H100 GPUs for about 28 hours, and Appendix~\ref{app:settings} lists the remaining settings.

\begin{figure}[t]
\centering
\includegraphics[width=\linewidth]{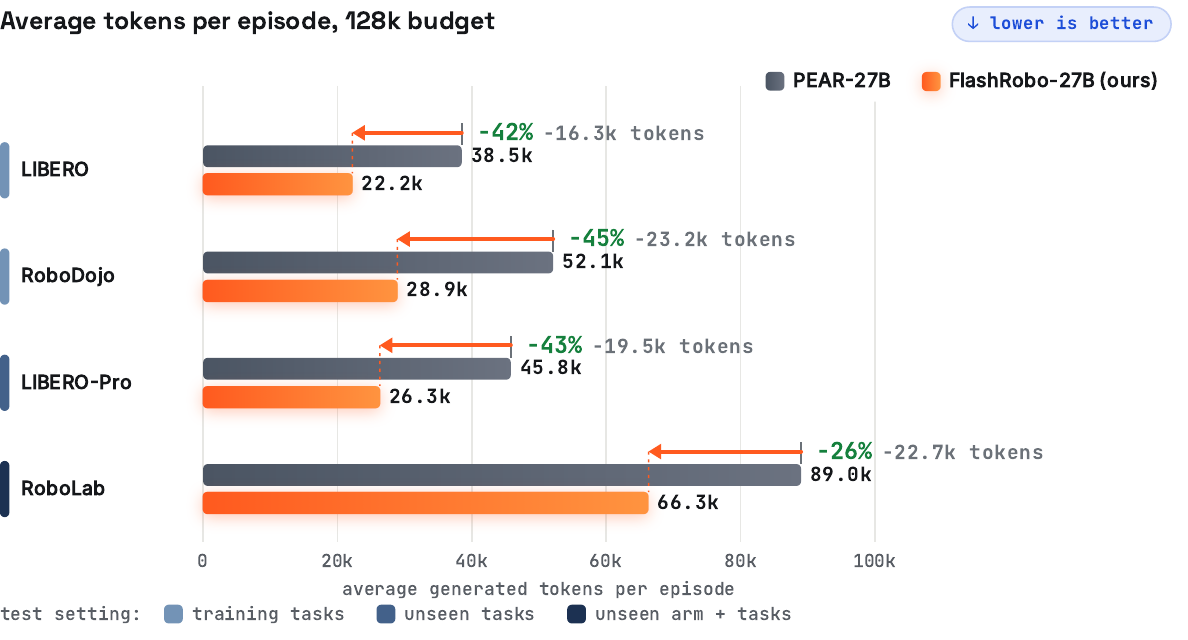}
\caption{\textbf{FlashRobo-27B writes 26 to 45\% fewer tokens per episode than PEAR-27B.} Generated tokens per episode at a 128k budget, failures included; the arrow and the green label give the saving on each benchmark. The bar at the left of a benchmark is the color of its test setting (Table~\ref{tab:bench}). PEAR-27B is evaluated by us.}
\label{fig:tokens}
\end{figure}

\begin{table}[!ht]
\caption{\textbf{Success rate (\%, higher is better) at two generation budgets.} Both policies are evaluated by us. LIBERO and RoboDojo hold the training tasks, LIBERO-Pro unseen tasks, and RoboLab-120 an unseen arm with unseen tasks. \textbf{Bold} marks the best value per column, and green (red) arrows give the gain (drop) of FlashRobo-27B over PEAR-27B in points.}
\label{tab:success}
\centering\small
\resizebox{\ifdim\width>\linewidth\linewidth\else\width\fi}{!}{%
\begin{tabular}{lcccccccc}
\toprule
 & \multicolumn{4}{c}{64k budget} & \multicolumn{4}{c}{128k budget} \\
\cmidrule(lr){2-5}\cmidrule(lr){6-9}
Policy & LIBERO & RoboDojo & LIBERO-Pro & RoboLab-120 & LIBERO & RoboDojo & LIBERO-Pro & RoboLab-120 \\
\midrule
\grouprow{9}{Base policy}
PEAR-27B & 68.3 & 52.1 & 57.9 & 20.0 & 71.6 & \textbf{71.3} & 62.6 & 31.7 \\
\grouprow{9}{FlashRobo (ours)}
FlashRobo-27B & \textbf{73.1}\up{4.8} & \textbf{66.2}\up{14.1} & \textbf{62.8}\up{4.9} & \textbf{27.9}\up{7.9} & \textbf{74.3}\up{2.7} & 69.5\down{1.8} & \textbf{63.6}\up{1.0} & \textbf{33.3}\up{1.6} \\
\bottomrule
\end{tabular}%
}
\end{table}

\paragraph{Fewer tokens.}
Figure~\ref{fig:tokens} compares the generated tokens per episode of the two policies.
At a 128k budget, FlashRobo-27B writes 0.58$\times$ the tokens of PEAR-27B on LIBERO, 0.57$\times$ on LIBERO-Pro, and 0.55$\times$ on RoboDojo.
On RoboLab-120, which uses an arm that post-training never saw, the fraction is 0.74$\times$.
At a 64k budget the fractions are 0.65 to 0.69$\times$ on the first three benchmarks and 0.79$\times$ on RoboLab-120, since the budget cuts the long episodes of PEAR-27B short.
Per decision, FlashRobo-27B writes 1.36k tokens on average over 26,435 LIBERO decisions, with a median of 454, against the 3.23k reported for PEAR-27B \citep{pear}, a ratio of 2.4.

\paragraph{No loss of success.}
Table~\ref{tab:success} gives the success rates.
FlashRobo-27B is above PEAR-27B on seven of the eight benchmark and budget pairs, by 4.4 percentage points on average over the eight.
The gain is largest at a 64k budget, 4.8 to 14.1 points, where shorter reasoning lets more episodes finish within the budget.
On RoboDojo at a 128k budget, FlashRobo-27B is 1.8 points below PEAR-27B, the one pair of the eight where it is behind.
At 256k, the budget of the PEAR paper, the two are within 3.1 points of each other on every benchmark (Appendix~\ref{app:all}).

\subsection{Multi-token prediction: acceptance length 4.06, 3.5$\times$ faster decoding}
\label{sec:draft}

\paragraph{Draft model.}
Multi-token prediction, known in the literature as speculative decoding \citep{specdec}, lets a small draft model propose several tokens that the policy verifies in one forward pass.
We use the DFlash2 block draft model \citep{dflash,dflash2blog}: five layers that read the hidden states of the 27B policy and propose the next 7 tokens in one pass.
The policy verifies the block by rejection sampling, so the output is distributed exactly as without a draft model and only the speed changes.
The acceptance length $a$ is the number of tokens per verification step.

\paragraph{Training on the policy's own rollouts.}
An off-the-shelf draft model is trained on general text, while the policy writes long chains of spatial reasoning that end in a JSON action.
To close this gap, we fine-tune the DFlash2 draft model of Qwen3.8-27B \citep{dflash2inco} on robot rollouts of the policy, with failed episodes included.
The label at each position is the policy's own next-token distribution, and the loss is the expected number of accepted tokens per block.
Training has two stages: 60,000 steps on 6,490 LIBERO episodes of PEAR-27B, with 376 million generated tokens, and then 3,000 steps on 296 LIBERO episodes of FlashRobo-27B.
The second stage changes the offline acceptance by 0.2\%, so the draft model of the first stage already transfers to the post-trained policy.

\begin{figure}[t]
\centering
\includegraphics[width=\linewidth]{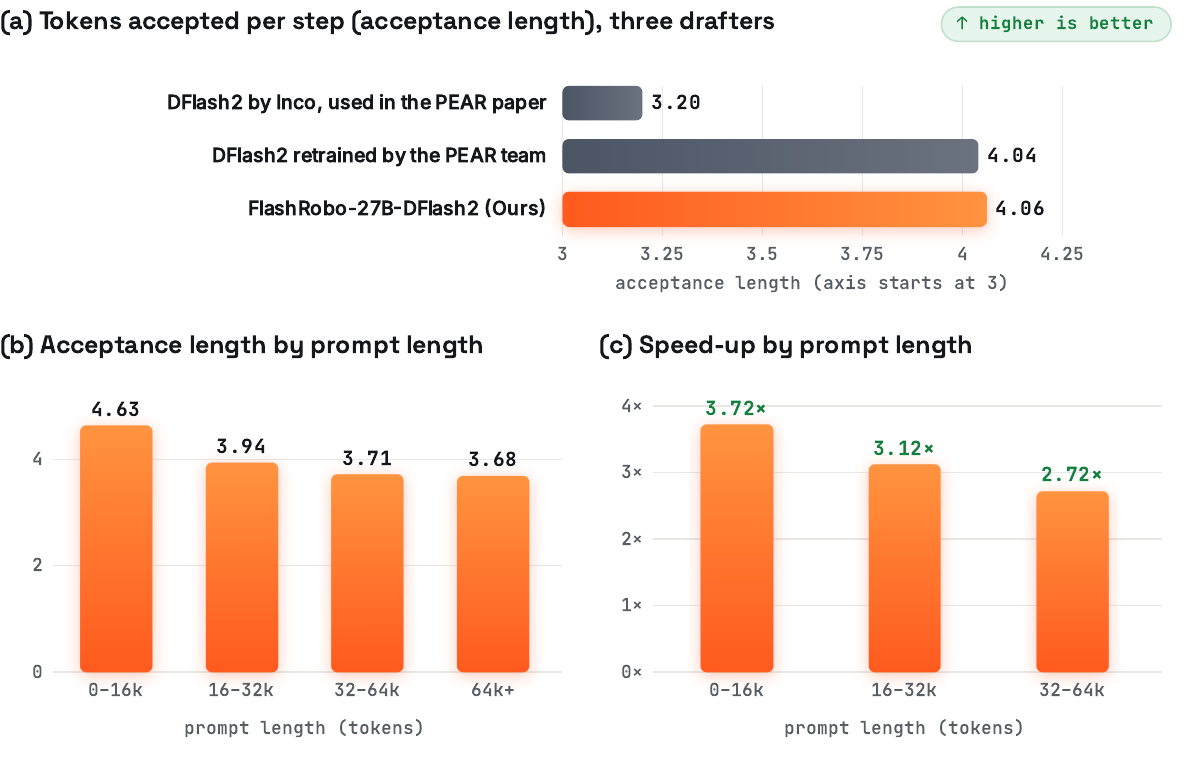}
\caption{\textbf{A draft model trained on the policy's rollouts accepts 4.06 tokens per step.} (a) Acceptance length of three draft models on the same 27B policy, all measured by us: the DFlash2 of Inco \citep{dflash2inco} used in the PEAR paper, the one retrained by the PEAR team \citep{dflash2pear}, and ours. (b) Acceptance length of our draft model by prompt length, over 44,623 decisions of FlashRobo-27B on LIBERO and LIBERO-Pro. (c) Decoding speed-up of our draft model over autoregressive decoding by prompt length, in SGLang on 2$\times$ H100.}
\label{fig:draft}
\end{figure}

\paragraph{Results.}
Figure~\ref{fig:draft}a compares three draft models on the same policy.
The draft model used in the PEAR paper accepts 3.2 tokens per step, the one that the PEAR team later retrained \citep{dflash2pear} accepts 4.04, and ours accepts 4.06 over 44,623 decisions of FlashRobo-27B on LIBERO and LIBERO-Pro.
The acceptance length falls with the prompt length, from 4.63 below 16k tokens to 3.68 above 64k (Figure~\ref{fig:draft}b), so long contexts are harder to draft.
In SGLang \citep{sglang} on 2$\times$ H100, decoding with our draft model is 3.54$\times$ faster than autoregressive decoding on the decisions of FlashRobo-27B, and the speed-up ranges from 3.72$\times$ below 16k tokens to 2.72$\times$ between 32k and 64k (Figure~\ref{fig:draft}c).

\begin{figure}[!t]
\centering
\includegraphics[width=\linewidth]{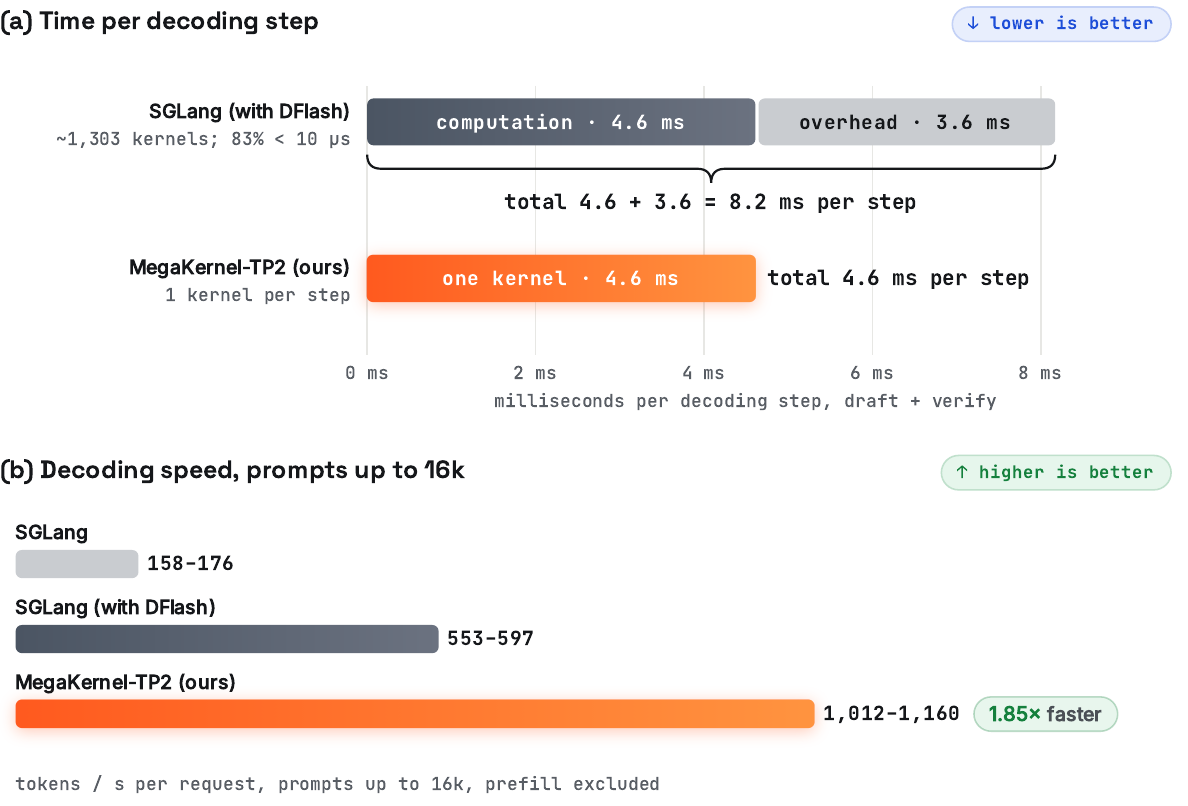}
\caption{\textbf{MegaKernel-TP2 runs a decoding step in 4.6 ms and decodes above 1,000 tokens per second.} One request at a time on 2$\times$ B300, the same NVFP4 weights and draft model. (a) Time per decoding step, i.e., draft plus verify: SGLang spends 3.6 ms of its 8.2 ms on launching and synchronizing about 1,300 kernels, and one persistent kernel removes this part. (b) Decoding speed for prompts up to 16k tokens, prefill excluded, as the range of the four benchmark means; plain SGLang is an estimate.}
\label{fig:deploy}
\end{figure}

\subsection{Deployment optimization: 1.7$\times$ faster than SGLang, above 1,000 TPS}
\label{sec:deploy}

\paragraph{Where the time of a step goes.}
At batch size one, a decoding step of a 27B model is a few milliseconds of computation.
However, SGLang on 2$\times$ B300 runs about 1,300 GPU kernels per step of multi-token prediction, and 83\% of them are shorter than 10 $\mu$s.
A step then takes 8.2 ms, of which the kernel launches and their synchronization are a large part.

\paragraph{One kernel per step, on two GPUs.}
To remove this overhead, the whole step runs as one persistent kernel: every layer of the 27B policy, the sampler, and the draft model.
We build on PEAR's open-source megakernel code \citep{pear,megakernel}, which does this on one GPU, and extend it to tensor parallelism across two GPUs.
Each GPU holds half of the attention heads and half of the MLP columns of every layer, with the same sharding as vLLM \citep{vllm}.
After each row-parallel operation the two GPUs exchange their partial sums over NVLink, which gives 128 exchanges per step at about 1.9 $\mu$s each.
The output head, the embeddings, and the draft model are replicated on both GPUs, so sampling and drafting need no communication.

\paragraph{Low-precision weights.}
The policy is served with NVFP4 weights and a BF16 KV cache.
We quantize with NVIDIA's recipe for Qwen3.8-27B and replace only the calibration set, which consists of 640 samples of the policy's own robot trajectories.

\begin{figure}[!ht]
\centering
\includegraphics[width=\linewidth]{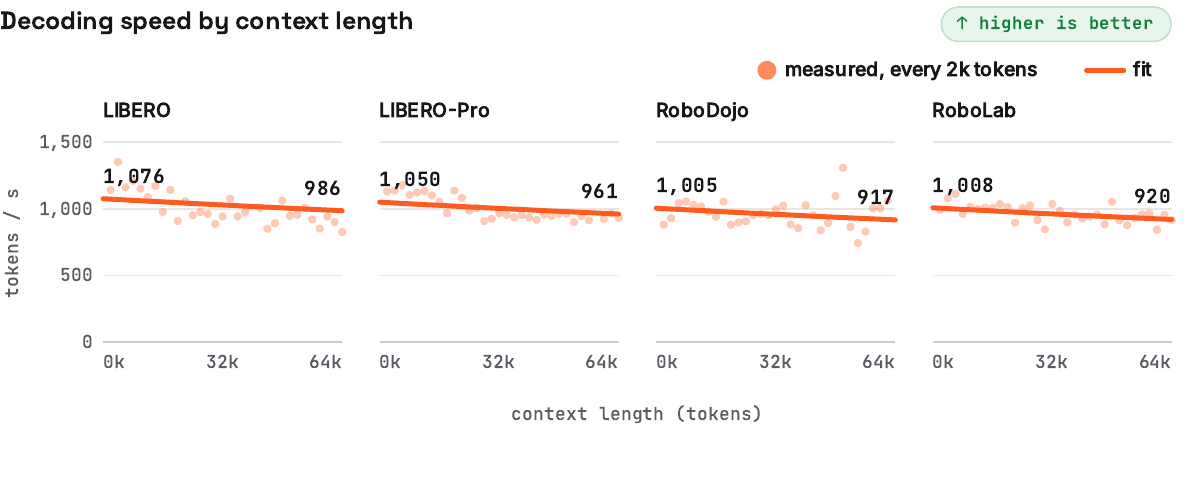}
\caption{\textbf{The decoding speed of MegaKernel-TP2 falls slowly with the context.} Measured points every 2k tokens and the fit of the step time as a linear function of the context length, for the four benchmarks; the numbers are the fitted speeds at the two ends.}
\label{fig:ctx}
\end{figure}

\paragraph{Results.}
Figure~\ref{fig:deploy} compares MegaKernel-TP2 with SGLang on the same weights, draft model, and GPUs.
A decoding step takes 4.6 ms in the fused kernel against 8.2 ms in SGLang (Figure~\ref{fig:deploy}a), and one launch spends 3.19 ms in the policy and 0.53 ms in the draft model.
For prompts up to 16k tokens, MegaKernel-TP2 decodes 1,012 to 1,160 tokens per second across the four benchmarks against 553 to 597 for SGLang with the same draft model (Figure~\ref{fig:deploy}b).
Over whole episodes, with the prefill included and prompts that grow to 64k tokens, it reaches 803 to 880 tokens per second against 423 to 534, which is 1.7$\times$ faster on average over the four benchmarks.
The step time grows slowly with the context, by about 0.0052 ms per thousand tokens on top of 3.75 ms (Figure~\ref{fig:ctx}).

\section{End-to-end time analysis: 14$\times$ less thinking}
\label{sec:e2e}
This section composes the three factors of Equation~\ref{eq:time} into the time of a decision.

\begin{figure}[!ht]
\centering
\includegraphics[width=0.92\linewidth]{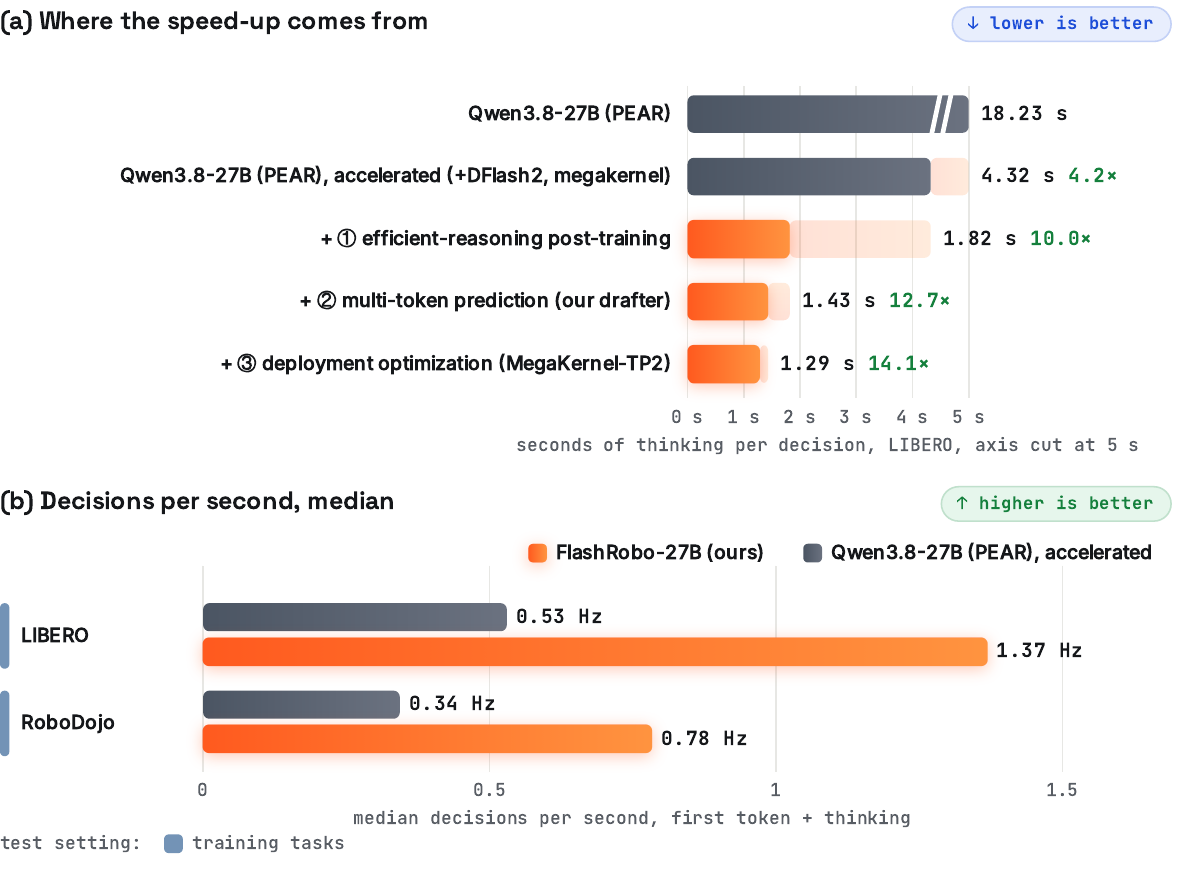}
\caption{\textbf{Three components take the thinking time of a LIBERO decision from 18.2 s to 1.3 s.} (a) Seconds of thinking per decision, adding one component at a time; the green label is the speed-up over the first bar, and the axis is cut at 5 s. (b) Decisions per second at the median decision length, counting the time to the first token (0.3 s) and the thinking time.}
\label{fig:e2e}
\end{figure}

\paragraph{From 18.2 s to 1.3 s.}
Figure~\ref{fig:e2e}a adds one component at a time on LIBERO.
PEAR-27B writes 3.23k tokens per decision, which takes 18.2 s with plain autoregressive decoding at 177 tokens per second and 4.3 s in its published deployment at 747 tokens per second.
With \cone{}, the 1.36k tokens of FlashRobo-27B take 1.8 s at the same speed.
With \ctwo{}, the acceptance length rises from 3.2 to 4.06, which by Equation~\ref{eq:time} brings this to 1.4 s.
With \cthree{}, the measured speed of 1,054 tokens per second at a 15k context gives 1.3 s.
The overall factor of 14 against PEAR-27B without acceleration is the product of three factors that are measured separately, 2.4 for the tokens, 3.5 for the draft model, and 1.7 for the megakernel, and the factor against the published deployment is 3.4.

\paragraph{Decision rate.}
The median decision is shorter than the mean, since a few decisions reason at length.
On LIBERO the median decision of FlashRobo-27B has 454 tokens, so a decision takes 0.73 s with the 0.3 s to the first token, against 1.9 s for the 1,185 tokens of PEAR-27B at its published speed.
The policy frequency rises from 0.53 to 1.37 Hz on LIBERO and from 0.34 to 0.78 Hz on RoboDojo (Figure~\ref{fig:e2e}b), i.e., to about 1 Hz.

\section{Generalization analysis: +10.3 points over $\pi_{0.5}$ on unseen tasks}
\label{sec:general}
\begin{figure}[t]
\centering
\includegraphics[width=0.82\linewidth]{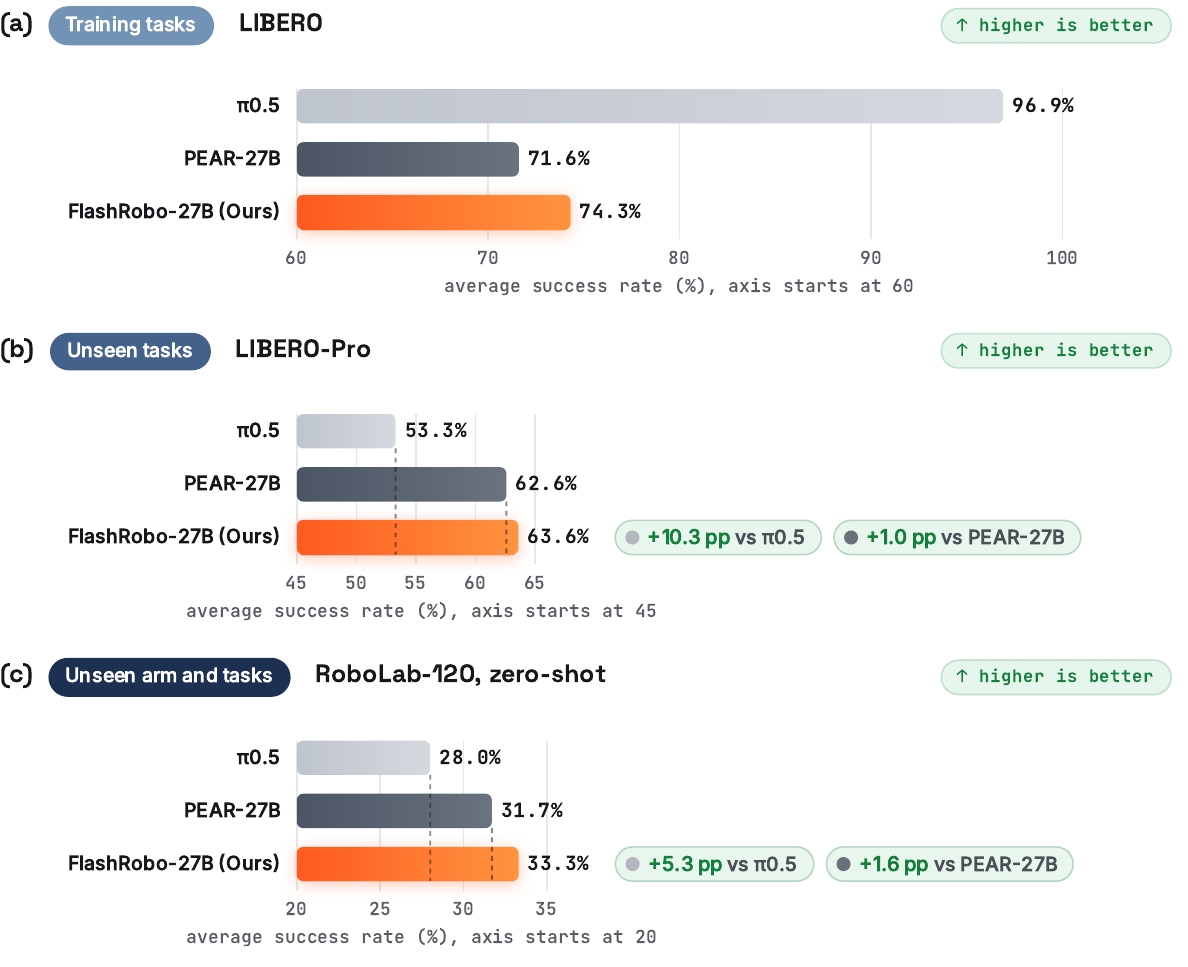}
\caption{\textbf{FlashRobo-27B leads $\pi_{0.5}$ by 10.3 points on unseen tasks and by 5.3 points on an unseen arm.} Success rate at a 128k budget on (a) the training tasks of LIBERO, (b) the unseen tasks of LIBERO-Pro, with new instructions, swapped objects, and moved layouts, and (c) RoboLab-120, with a Franka arm and a Robotiq gripper in another simulator and 120 new tasks, without any training on it. The value axes are cut. $\pi_{0.5}$ is the published number, from the PEAR paper~\citep{pear} for LIBERO and LIBERO-Pro and from its leaderboard~\citep{robolabboard} for RoboLab-120.}
\label{fig:success}
\end{figure}

Shorter reasoning could cost generalization, so we compare FlashRobo-27B with PEAR-27B and with published action models on tasks of increasing distance from training (Figure~\ref{fig:success} and Table~\ref{tab:published}, 128k budget).

\begin{table}[!t]
\caption{\textbf{FlashRobo-27B against PEAR-27B and published action-model policies (success rate in \%, higher is better).} FlashRobo-27B is in bold, and the green arrows give its gain over PEAR-27B in points; both VLM policies are evaluated by us at a 128k budget. The two upper rows are published numbers: $\pi_{0.5}$~\citep{pi05} from the PEAR paper~\citep{pear} (LIBERO, LIBERO-Pro) and from the RoboLab-120 leaderboard~\citep{robolabboard}; DreamZero~\citep{dreamzero} from WISE~\citep{wise} (LIBERO) and the RoboLab-120 leaderboard~\citep{robolabboard}. $\dagger$: from Cycle WAM~\citep{cyclewam}, on four selected conditions.}
\label{tab:published}
\centering\small\renewcommand{\arraystretch}{1.28}
\begin{tabular}{lccc}
\toprule
 & \settingchip{setfit}{Training tasks} & \settingchip{setunseen}{Unseen tasks} & \settingchip{setood}{Unseen arm and tasks} \\
\cmidrule(lr){2-2}\cmidrule(lr){3-3}\cmidrule(lr){4-4}
Policy & LIBERO & LIBERO-Pro & RoboLab-120 \\
\midrule
\grouprow{4}{Published action models}
$\pi_{0.5}$ (VLA) & 96.9 & 53.3 & 28.0 \\
DreamZero (WAM) & 75.1 & 13.5$^{{\dagger}}$ & 25.7 \\
\grouprow{4}{VLM policies, evaluated by us}
PEAR-27B & 71.6 & 62.6 & 31.7 \\
\textbf{FlashRobo-27B (ours)} & \textbf{74.3}\gain{2.7} & \textbf{63.6}\gain{1.0} & \textbf{33.3}\gain{1.6} \\
\bottomrule
\end{tabular}
\end{table}

\paragraph{Training tasks.}
On LIBERO, FlashRobo-27B reaches 74.3\% against 71.6\% for PEAR-27B.
The vision-language-action model $\pi_{0.5}$ \citep{pi05}, which is fine-tuned on LIBERO demonstrations, reaches 96.9\% and remains far ahead on the tasks it was trained on.

\paragraph{Unseen tasks.}
On LIBERO-Pro, FlashRobo-27B reaches 63.6\%, which is 10.3 points above $\pi_{0.5}$ and 1.0 point above PEAR-27B.
The advantage of $\pi_{0.5}$ on the training tasks therefore does not carry over to perturbed instructions, objects, and layouts.

\paragraph{Unseen arm and tasks.}
On RoboLab-120, FlashRobo-27B reaches 33.3\% without any training on this benchmark, 5.3 points above $\pi_{0.5}$ at 28.0\% and 1.6 points above PEAR-27B.
The shorter reasoning therefore keeps the transfer to an arm that neither VLM policy was trained on.

\section{Limitations and future work}
\label{sec:limits}
\paragraph{One pose per decision.}
A decision of a VLM policy moves the arm to one end-effector pose, so the policy acts one pose at a time even when it decides at 1.37 Hz.
The reasoning rate and the control rate are therefore coupled.
A direction for future work is to let one round of reasoning commit to several poses, or to hand the motion between two poses to a low-level controller, so that faster reasoning turns into smoother motion.

\paragraph{The tail of long decisions.}
The median decision has 454 tokens while the mean is 1.36k, so a few decisions still reason for several seconds.
The reward of Equation~\ref{eq:reward} shortens the reasoning of an episode as a whole and does not bound a single decision.
A per-decision budget, or an effort level that the policy chooses for each decision, would address this tail.

\paragraph{Growing context.}
The context of an episode is never truncated, and both speed factors degrade as it grows: the acceptance length falls from 4.63 below 16k tokens to 3.68 above 64k, and the step time grows with the context.
Long episodes also exhaust the generation budget: raising it from 64k to 256k adds 7.5 points of success to FlashRobo-27B on RoboLab-120 and 0.9 to 3.3 points on the other three benchmarks (Table~\ref{tab:all}).
Compacting or summarizing the history of an episode is the natural next step.

\paragraph{From simulation to robots, and from one model to many.}
All results are in simulation, with one 27B base model that is served on two GPUs per robot.
The next steps are a closed-loop deployment on a real arm, the same pipeline on smaller policies such as the 4B model of Neso \citep{neso}, and tensor parallelism over four GPUs, which is designed but not measured.

\paragraph{Precision on trained tasks.}
On the tasks that action models are trained on, the VLM-native route is still behind: $\pi_{0.5}$ reaches 96.9\% on LIBERO against 74.3\% for FlashRobo-27B at a 128k budget.
Closing this gap without giving up the transfer to unseen tasks is the main open problem of the route.

\section{Related work}
\label{sec:related}
\paragraph{Action models.}
VLAs such as $\pi_{0.5}$ \citep{pi05} attach an action decoder to a vision-language backbone and are trained on robot demonstrations, and WAMs such as DreamZero \citep{dreamzero} predict actions together with future video \citep{wise,cyclewam}.
Both address the tasks of this report with a model that is specific to action.
FlashRobo keeps the general model instead and treats manipulation as a task of the same kind as coding, mathematics, and computer use, so the cost to remove is that of general reasoning.

\paragraph{VLMs as robot policies.}
PEAR \citep{pear} trains a 27B reasoning model by reinforcement learning in simulation to output end-effector actions after a chain of thought, and Neso \citep{neso} reaches a similar policy with a curriculum and context annealing and distills it into a 4B model.
RoMA \citep{roma} scales the number of generated training environments to 5,000 and reports zero-shot transfer to LIBERO-Pro and RoboLab-120.
Without any policy training, MotorMind \citep{motormind} drives a general VLM through a manipulation harness, and SenseNova-RoboRSI \citep{roborsi} uses the VLM as an agent that calls an action model or writes code.
These works make the VLM a capable policy, and PEAR names its speed as an open problem that it leaves to future work.
FlashRobo takes such a policy as given and shortens the time of its decisions.

\paragraph{Efficient reasoning.}
Reasoning models can be made to think less through prompts, training objectives, and early exits \citep{effreason}.
Our reward belongs to the training objectives and differs in its gate: it prefers shorter successes only where the policy already succeeds, so that length is never traded against a rare success.

\paragraph{Multi-token prediction.}
Multi-token prediction verifies the proposals of a draft model without changing the output distribution \citep{specdec}, and DFlash \citep{dflash,dflash2blog} drafts a block of tokens from the target's hidden states.
We keep this architecture and change the training data to the policy's own rollouts.

\paragraph{Megakernels.}
A megakernel runs a whole forward pass as one persistent GPU kernel and thereby removes the launch overhead between small kernels \citep{megakernel}, and PEAR releases one for single-GPU decoding of its policy.
We extend that kernel to two GPUs instead of writing a new one.

\section{Open source}
\label{sec:release}
{\sloppy
We release the pipeline at \url{https://github.com/xiyuanyang45/FlashRobo}: the post-training recipe with the reward of Equation~\ref{eq:reward} (\href{https://github.com/xiyuanyang45/FlashRobo/tree/main/1_post_training}{\texttt{1\_post\_training}}), the training of the draft model (\href{https://github.com/xiyuanyang45/FlashRobo/tree/main/2_multi_token_prediction}{\texttt{2\_multi\_token\_prediction}}), the deployment code with the NVFP4 quantization and MegaKernel-TP2 (\href{https://github.com/xiyuanyang45/FlashRobo/tree/main/3_deployment}{\texttt{3\_deployment}}), and the evaluation (\href{https://github.com/xiyuanyang45/FlashRobo/tree/main/evaluation}{\texttt{evaluation}}).
Three checkpoints are on Hugging Face: the post-trained policy \href{https://huggingface.co/DCTR/FlashRobo-27B}{\texttt{DCTR/FlashRobo-27B}} in BF16, its NVFP4 weights \href{https://huggingface.co/DCTR/FlashRobo-27B-NVFP4}{\texttt{DCTR/FlashRobo-27B-NVFP4}}, and the draft model \href{https://huggingface.co/DCTR/FlashRobo-27B-DFlash2}{\texttt{DCTR/FlashRobo-27B-DFlash2}}.
The project page at \url{https://xiyuanyang45.github.io/FlashRobo/} shows videos of the policy next to GPT 6 Astral, Opus 5.5, and Qwen3.8-27B (PEAR) + DFlash on the same tasks.\par}

\clearpage
\bibliographystyle{unsrtnat}
\bibliography{reference}

\clearpage
\appendix
\section*{Appendix}
\startcontents[appendix]
\printcontents[appendix]{}{1}{\setcounter{tocdepth}{1}}
\vspace{6pt}

\section{Results at the three budgets}
\label{app:all}
Table~\ref{tab:all} lists the success rate and the generated tokens per episode of both policies at 64k, 128k, and 256k.
At 256k, FlashRobo-27B still writes 0.47 to 0.63$\times$ the tokens of PEAR-27B.
With the largest budget, PEAR-27B catches up in success: the two policies differ by 2.0 points on LIBERO, 0.3 on LIBERO-Pro, 3.1 on RoboDojo, and 1.3 on RoboLab-120.
On RoboDojo, the paired difference of FlashRobo-27B to PEAR-27B is $-3.0$ points with a 95\% interval from $-9.1$ to $+3.0$.

\begin{table}[!ht]
\caption{\textbf{Success rate (\%) and generated tokens per episode (thousands, failures included) at the three generation budgets.} The last column is the token ratio of FlashRobo-27B to PEAR-27B at 256k.}
\label{tab:all}
\centering\small
\resizebox{\ifdim\width>\linewidth\linewidth\else\width\fi}{!}{%
\begin{tabular}{llccccccc}
\toprule
 & & \multicolumn{3}{c}{Success rate $\uparrow$} & \multicolumn{3}{c}{Tokens per episode $\downarrow$} & \\
\cmidrule(lr){3-5}\cmidrule(lr){6-8}
Benchmark & Policy & 64k & 128k & 256k & 64k & 128k & 256k & Ratio at 256k \\
\midrule
LIBERO & PEAR-27B & 68.3 & 71.6 & 72.5 & 25.9 & 38.5 & 48.5 &  \\
 & FlashRobo-27B & 73.1 & 74.3 & 74.5 & 17.3 & 22.2 & 23.0 & 0.47$\times$ \\
\addlinespace
RoboDojo & PEAR-27B & 52.1 & 71.3 & 72.6 & 38.7 & 52.1 & 55.1 &  \\
 & FlashRobo-27B & 66.2 & 69.5 & 69.5 & 25.0 & 28.9 & 28.9 & 0.52$\times$ \\
\addlinespace
LIBERO-Pro & PEAR-27B & 57.9 & 62.6 & 63.4 & 30.3 & 45.8 & 56.2 &  \\
 & FlashRobo-27B & 62.8 & 63.6 & 63.7 & 20.9 & 26.3 & 26.8 & 0.48$\times$ \\
\addlinespace
RoboLab-120 & PEAR-27B & 20.0 & 31.7 & 36.7 & 49.2 & 89.0 & 143.0 &  \\
 & FlashRobo-27B & 27.9 & 33.3 & 35.4 & 38.9 & 66.3 & 90.0 & 0.63$\times$ \\
\bottomrule
\end{tabular}%
}
\end{table}

\section{Training and serving settings}
\label{app:settings}
\paragraph{Post-training.}
GRPO with 12 groups of 8 rollouts per step, 76 steps, learning rate $2\times10^{-5}$, LoRA rank 64 and alpha 128.
The gate threshold is 0.5, and a RoboDojo failure that breaks the scene earns $-0.25$ instead of 0.
The generation budget per training episode is 64k on LIBERO and 96k on RoboDojo.

\paragraph{Draft model.}
Five layers with 1.665 billion trained parameters and block size 8, sharing the embedding and the output head of the policy.
The labels are the policy's top-$p$ 0.95 distribution.
The first stage uses a learning rate of $3\times10^{-4}$ and the second $3\times10^{-5}$.

\paragraph{Serving.}
2$\times$ B300 with NVLink, one request at a time, 144 cooperative thread arrays per launch.
The baseline is SGLang 0.5.23 with DFlash and tensor parallelism 2 on the same weights and draft model.

\section{Prompts and picture cards}
\label{app:cards}
\begin{figure}[!ht]
\centering
\includegraphics[width=\linewidth]{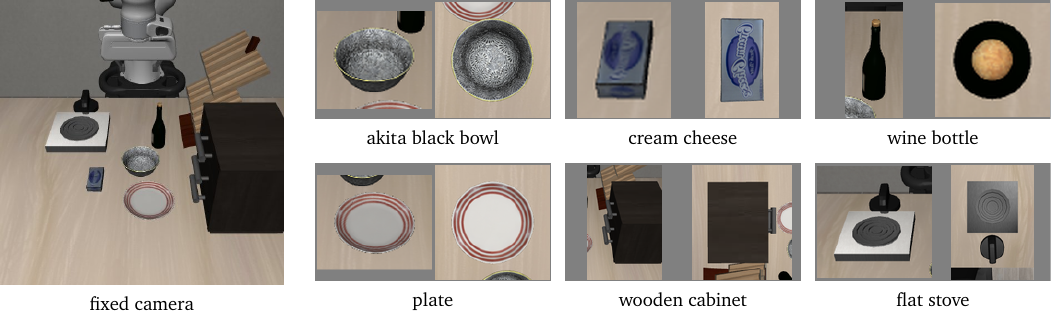}
\caption{\textbf{Picture cards of a LIBERO scene.} Left: the first frame of the fixed camera. Right: six of the seven cards of this scene, each with the view of the fixed camera and the view from straight above.}
\label{fig:cards}
\end{figure}

FlashRobo-27B sees PEAR's prompt plus one picture card per scene object, in training and in evaluation.
The cards come in the first user turn, after the camera frames, and each one follows the name of its object.
A card is $256\times128$ pixels, i.e., 64 tokens, and shows the object twice (Figure~\ref{fig:cards}).
On LIBERO and LIBERO-Pro, the left view is cut from the frame of the fixed camera, and the right view is rendered by the simulator from straight above, turned as the wrist camera sees the object.
On RoboDojo, both views are cut from the first frame of the head camera: the object with its surroundings on the left, and a close-up on the right.
The object names and the image regions come from the simulator.

\end{document}